\documentclass[10pt,twocolumn,letterpaper]{article}

\usepackage[pagenumbers]{cvpr}

\usepackage{cuted}
\usepackage{currfile}
\usepackage{caption}
\usepackage{multirow}

\newcommand{\ours}{TeamEgoWAM\xspace}

\definecolor{cvprblue}{rgb}{0.21,0.49,0.74}
\usepackage[pagebackref,breaklinks,colorlinks,allcolors=cvprblue]{hyperref}

\title{TeamEgoWAM: A Joint World–Action Model for Egocentric Teams}

\author{
Junjue Liao\textsuperscript{1} \quad
Jiuming Liu\textsuperscript{2} \quad
Myron Mo\textsuperscript{3} \quad
Yuhu Guo\textsuperscript{4} \\[0.2em]
Lu Chen\textsuperscript{5} \quad
Alejandro Sztrajman\textsuperscript{6} \quad
Fangcheng Zhong\textsuperscript{1} \\[0.5em]
\textsuperscript{1}Peking University \quad
\textsuperscript{2}University of Cambridge \quad
\textsuperscript{3}Carnegie Mellon University \\[0.15em]
\textsuperscript{4}Joy Future Academy, JD.com \quad
\textsuperscript{5}Zhejiang University \quad
\textsuperscript{6}University College London
}

\begin{document}
\maketitle
\begin{strip}
\centering
\includegraphics[width=.95\linewidth]{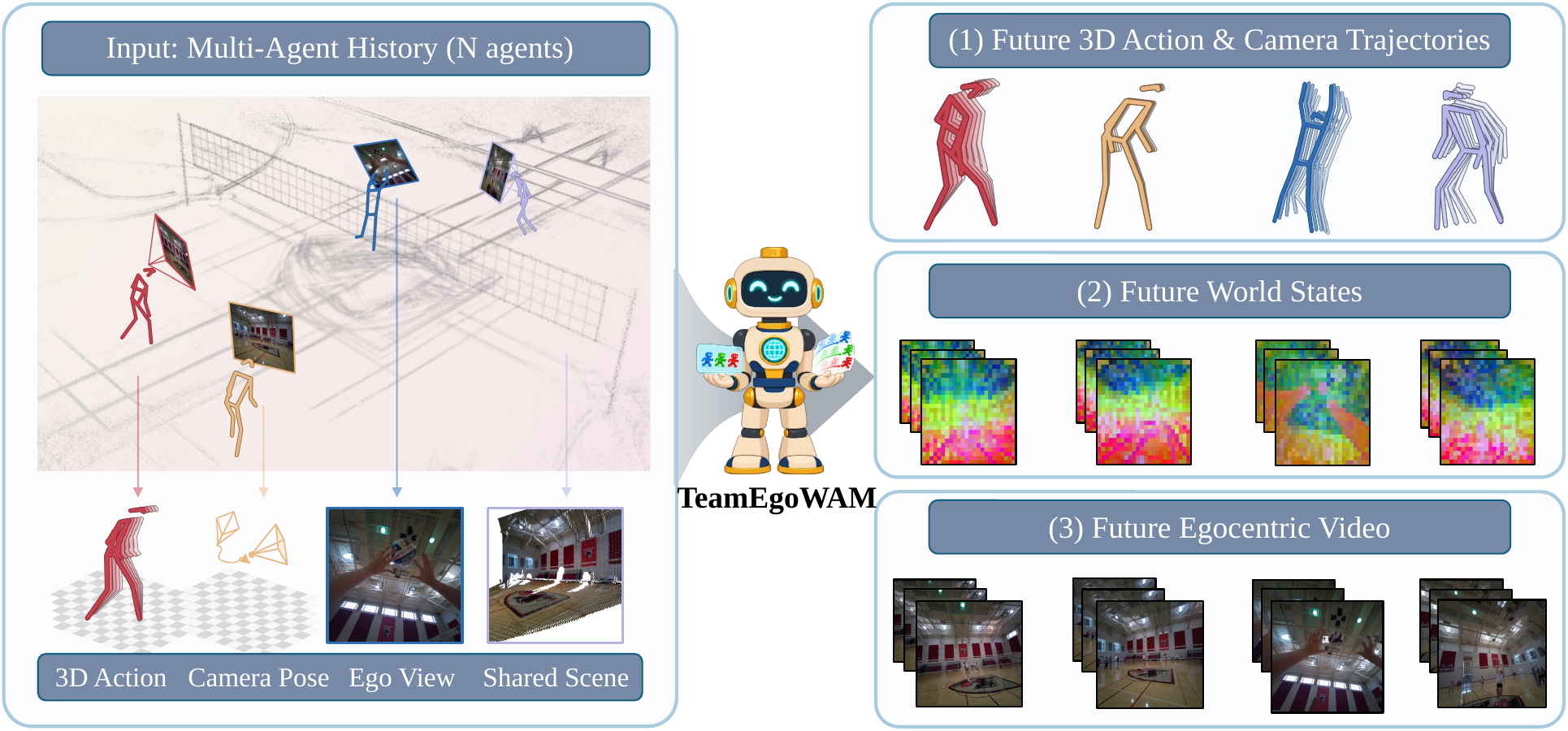}
\captionsetup{hypcap=false}
\captionof{figure}{\textbf{\ours.} Given a short history of every agent's egocentric video and 3D action (body joints and camera pose), together with a scene reconstruction shared across agents (left), one model jointly forecasts (right)
(1)~the future 3D action of every agent and the camera trajectory derived from that action,
(2)~each agent's future \emph{world state}, \ie, the frozen V-JEPA~2.1~\cite{murlabadia2026vjepa21} feature map of its next first-person view, and
(3)~the egocentric observation itself, decoded from the predicted state by a video diffusion decoder.
The number of agents is variable (2--4 in our experiments). Each agent's view forms its own input sequence, holding that view's observations and the action histories of \emph{all} agents, and every sequence passes separately through the same shared predictor.}
\captionsetup{hypcap=true}
\label{fig:\currfilebase}%
\end{strip}

\begin{abstract}
Humans achieve coordinated group behavior by anticipating mutual movements and visual changes. However, developing a shared world action model with multi-agent perception and interaction remains an open problem. To this end, we propose \ours, a multi-agent egocentric world action model which jointly forecasts the 3D action of a variable number of people and corresponding future egocentric representations.
A unified predictor is shared across all views, where each view reads its own observations together with the action histories of all agents to forecast the future world states and actions of all agents. Integrated with a Wan-based video decoder, \ours can also roll out high-fidelity egocentric videos.
Extensive experiments demonstrate state-of-the-art performance on human action prediction, multi-agent world-state prediction, and egocentric video generation. On the Harmony4D and EgoHumans datasets, \ours reduces the joint position error by 13.3\%. Our predicted egocentric world states outperform the single-agent counterpart EgoAgent by 31.6 points. Furthermore, our generated egocentric video achieves at least 10.3\% lower LPIPS than other multi-agent video world models. Used as a data generator for embodied policies, \ours further lowers the joint error of a Diffusion Policy by up to 11.5\%.
Code will be released upon publication.
\end{abstract}

\section{Introduction}
\label{sec:intro}

A world action model (WAM) learns both how an agent acts and how its world responds: from what the agent has observed, it predicts the agent's next actions together with the future state of its surroundings~\cite{song2026uniwam,luo2026beingh07,li2026egowam,ctrlwam2026}.
The two predictions inform each other: foreseeing how the scene will change constrains which actions are plausible, and the actions in turn determine how the scene changes.

This coupling is tightest in the egocentric view.
Egocentric WAMs learn it from first-person human video~\cite{grauman2022ego4d,grauman2024egoexo4d}: EgoAgent~\cite{chen2025egoagent} and EgoTwin~\cite{xiu2026egotwin} forecast the wearer's 3D motion together with their future view, and recent robot WAMs~\cite{li2026egowam,luo2026beingh07} predict future world states in a latent space rather than in pixels.

However, most of existing models focus on single-agent setting. Teamwork and cooperation are essential in the physical world. To coordinate, each agent anticipates the others' next actions from their own view and adjusts their own~\cite{wolpert2003unifying,sebanz2006joint}.
This changes both halves of a WAM. The action half must forecast every agent, including those the wearer cannot see. The world half must be driven by these \emph{predicted} actions of the whole group. 

Neighboring lines of work each cover one half of this setting.
\emph{Multi-person motion prediction}~\cite{wang2021mrt,jeong2024t2p,zheng2025empmp} forecasts how interacting people move, but from skeletons alone, without what each person sees: an action model without a world.
\emph{Multi-agent video world models}~\cite{chung2026meworld,wu2025multiworld,gammaworld2026} generate synchronized views for several agents, but take every agent's future movement as input: a world without action prediction.
To the best of our knowledge, we are the first work to predict both the actions of a group and what each of its members will see.

\begin{figure*}[t]
    \centering
    \includegraphics[width=0.98\linewidth]{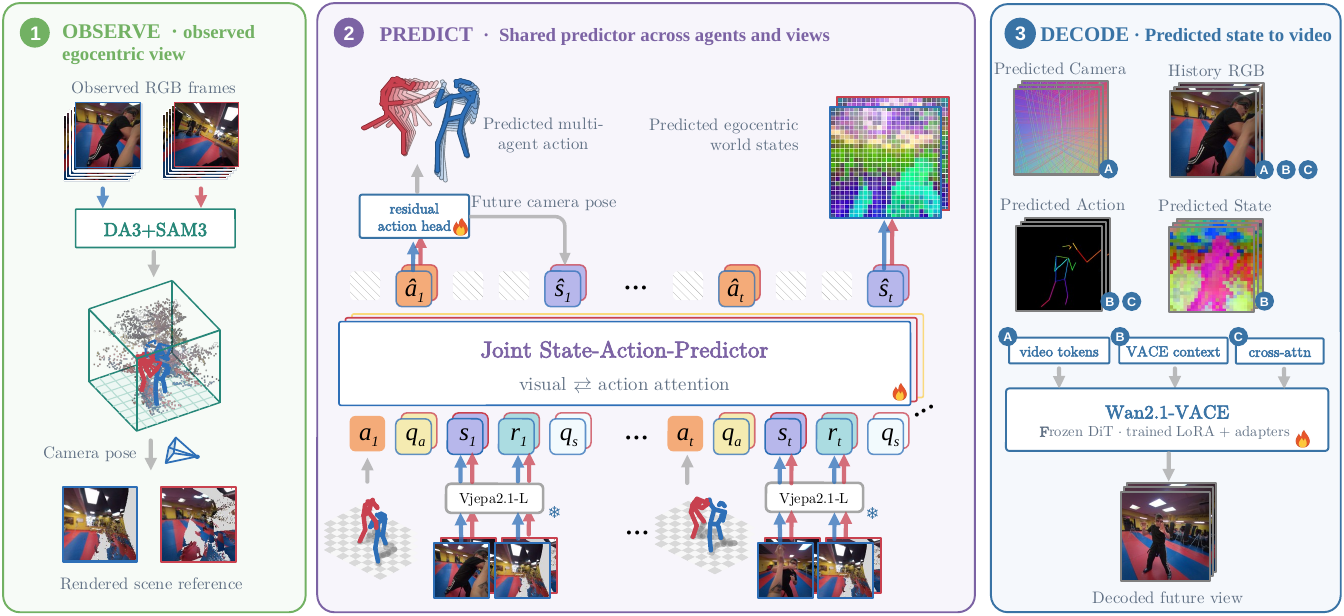}
    \vspace{-0.5em}
    \caption{\textbf{The overall framework of \ours.}
    \textbf{(1) Observe.} Each agent provides five history frames of egocentric RGB, 3D action (body joints and camera pose). Depth Anything~3~\cite{lin2025da3} and SAM~3~\cite{carion2025sam3} lift the observed frames into a person-free shared scene, which is rendered into every agent's future viewpoint as a background reference.
    \textbf{(2) Predict.} One state--action predictor with shared weights runs once per egocentric view (stacked layers, one color per view). The sequence of a view holds its own frozen V-JEPA~2.1~\cite{murlabadia2026vjepa21} state tokens $s_t$, reference tokens $r_t$ and state queries $q_s$, together with the action tokens $a_t$ and action queries $q_a$ of \emph{all} agents, including those outside the view. Each pass predicts the future world state $s'$ of its view; the action outputs of all passes are averaged and condition a multi-agent action head that generates the future action $a'$ of every agent.
    \textbf{(3) Decode.} Predicted camera, action and world state can be decoded into the future egocentric view by a Wan2.1-VACE~\cite{wan2025wan,jiang2025vace} decoder.}
    \label{fig:framework}
    \vspace{-1em}
\end{figure*}

We fill this gap with \ours, a multi-agent egocentric world action model (\cref{fig:teaser}; overview in \cref{fig:framework}).
Each agent in \ours predicts, from its own viewpoint, how everyone will move, including people out of view, and what it will see next.
A single predictor, initialized from V-JEPA~2.1~\cite{murlabadia2026vjepa21}, reads the agent's own egocentric history together with the past actions of all agents, and predicts world states in the embedding space of a frozen video encoder~\cite{assran2023ijepa,bardes2024vjepa}.
Every view contributes to one fused forecast of the group's actions, which in turn drives the prediction of what each agent will see; without per-person slots, the same network serves any group size.
The result is one shared representation with three readouts: the group's 3D actions, future world states and future egocentric videos, rendered by a video model~\cite{wan2025wan,jiang2025vace} conditioned on the predicted states, actions and cameras.

On native 2- to 4-person groups from Harmony4D~\cite{khirodkar2024harmony4d} and EgoHumans~\cite{khirodkar2023egohumans}, its action forecasts reduce JPE by \textbf{13.3}\% relative to the strongest multi-person forecaster~\cite{yin2026stmoe}, and its motion head generalizes from 3-person training scenes to 10-person crowds.
Its predicted world states retrieve the true future frame with \textbf{31.6} points higher Top-1 accuracy than the single-agent EgoAgent~\cite{chen2025egoagent} trained on the same data.
Decoded into egocentric video, its predictions achieve at least \textbf{10.3}\% lower LPIPS than multi-agent video world models~\cite{wu2025multiworld,gammaworld2026,savva2026solaris} under the same future motion, with views more consistent with each other although each is generated separately.
Finally, used as a training-data generator, its predicted group actions and world states lower the 0.5\,s joint error of a Diffusion Policy~\cite{chi2023diffusion} by up to \textbf{11.5}\%, a first step from a group WAM towards embodied policies.

Our contributions are as follows:
\begin{itemize}
\item We propose \ours, a multi-agent world action model that jointly forecasts future 3D human actions, egocentric world states, and videos of a variable number of interacting agents.
\item We propose a shared predictor architecture for inter-agent interaction, which substantially enhances prediction in multi-agent settings, as our ablation studies demonstrate.
\item \ours outperforms state-of-the-art methods on multi-agent action prediction, multi-agent egocentric video generation, and world-state prediction.
\item We show that \ours benefits embodied policies: used as a training-data generator, it lowers the joint errors of a Diffusion Policy, and it extends to robot data, both in simulation and on a real humanoid robot.

\end{itemize}

\section{Related Work}
\label{sec:related}

\subsection{Egocentric Perception}
Large-scale first-person video collections~\cite{grauman2022ego4d,grauman2024egoexo4d} have driven egocentric representation learning~\cite{lin2022egovlp,nair2022r3m}, and head-mounted capture of interacting people~\cite{zhang2022egobody,khirodkar2023egohumans,khirodkar2024harmony4d} provides synchronized views with 3D bodies and camera poses.
From a single egocentric stream, recent methods estimate the wearer's body~\cite{yuan2019egopose,li2023egoego,yi2025egoallo} and anticipate the wearer's next actions~\cite{furnari2019rulstm} or where other people will be~\cite{yagi2018future}.
However, these methods are commonly limited to perception and anticipation from one wearer's view. In contrast, \ours combines the views of all group members, ties every person's joints to where they appear in each view, and lifts the frames of all agents into one shared scene to anticipate future actions with cross-agent consistency.

\subsection{Predictive Representations and World Models}
\textbf{JEPA-based World Models.} World models predict how an environment evolves under actions~\cite{ha2018worldmodels}. Joint-embedding predictive architectures (JEPAs) learn representations by predicting the embeddings of a target from an observed context rather than reconstructing pixels~\cite{assran2023ijepa,bardes2024vjepa}. V-JEPA~2~\cite{assran2025vjepa2} scales this up and post-trains an action-conditioned latent world model. V-JEPA~2-AC is proposed for robotic planning, while V-JEPA~2.1~\cite{murlabadia2026vjepa21} adds a dense predictive loss that strengthens spatially grounded features. 

\vspace{3pt}\noindent\textbf{Egocentric World Models.} Recent egocentric world models condition on navigation commands~\cite{bar2025nwm} or whole-body pose~\cite{bai2025peva,tran2026egoexowm}, or generate video together with the wearer's action~\cite{xiu2026egotwin} or from given end-effector action with a projective scene memory~\cite{yan2026egogenesis}. As a pioneering work, EgoAgent~\cite{chen2025egoagent} jointly learns visual representations, future world states and 3D action, but from a single agent's egocentric observations and action history. 

\vspace{3pt}\noindent\textbf{Multi-agent World Models.} COMBO~\cite{zhang2025combo} predicts the effects of joint actions from partial egocentric observations. CtrlWAM~\cite{ctrlwam2026} jointly predicts video and several agents' trajectories in driving. Other multi-agent video world models~\cite{chung2026meworld,wu2025multiworld,gammaworld2026,savva2026solaris} generate synchronized views from every agent's given future actions.
\ours instead forecasts the articulated 3D action of the whole group and a future egocentric representation for each person from their observed histories.

\subsection{3D Human Motion Prediction}
Single-person forecasters model articulated dynamics with DCT trajectory representations~\cite{mao2019dct,guo2023simlpe} and capture multiple plausible futures with diffusion~\cite{chen2023humanmac} or flow matching~\cite{wang2026gsfm,lipman2023flow}.
Multi-person forecasters additionally model the dependencies between interacting people through local--global attention, interaction-aware trajectories or inter-person distance embeddings~\cite{wang2021mrt,jeong2024t2p,zheng2025empmp,peng2023tbiformer,xu2023jrformer,xiao2024iaformer,yin2026stmoe}, but forecast from skeletal histories alone. Visual-cue trajectory forecasters~\cite{saadatnejad2024socialtransmotion} prompt with poses and boxes of observed people, without egocentric views.
Distinct from previous methods, \ours jointly forecasts the group's 3D action and their egocentric visual futures.
\section{\ours}
\label{sec:method}
\subsection{Problem Definition and Architecture}
\textbf{Problem Definition.} 
Our goal is a world action model for a group of egocentric agents that can anticipate the action of the whole group, predict the future world state of every member and render each member's future egocentric view (\cref{fig:framework}).
It is built on one observation about groups: each agent anticipates both the changes in the environment and the actions of the others, and then adjusts their own action accordingly.
\ours therefore jointly predicts the action of the whole group (\cref{sec:action}) and the world state of each agent (\cref{sec:state}).

\vspace{3pt}\noindent\textbf{Joint Embedding--Action Prediction Architecture.} Given $N$ agents, each agent $i$ provides the egocentric observations $V^i=\{I^i_1,\dots,I^i_t\}$ and actions $a^i=\{a^i_1,\dots,a^i_t\}$. An action $a^i_t=(J^i_t, C^i_t)$ holds the 3D positions $J^i_t$ of 17 body joints and the camera pose $C^i_t$ of the agent's ego view. Following the joint-embedding predictive paradigm~\cite{assran2023ijepa,bardes2024vjepa}, states are the feature maps of a frozen V-JEPA~2.1 encoder~\cite{murlabadia2026vjepa21}, $s^i_t=E(I^i_t)\in\mathbb{R}^{h\times w\times d}$.

Following EgoAgent~\cite{chen2025egoagent}, \ours predicts actions and world states jointly.
The rollout proceeds in rounds of $K{=}5$ frames.
Each round has two steps. With $t'=t+K$,
\begin{align}
\text{action step:}\quad & \hat a^{1:N}_{t+1:t'} = f_\text{act}\big(a^{1:N}_{\le t},\, s^{1:N}_{\le t}\big), \label{eq:action}\\
\text{state step:}\quad & \hat s^{\,i}_{t'} = f_\text{state}\big(s^i_{t-K+1:t},\, \hat a^{1:N}_{t+1:t'},\, r^i\big), \label{eq:state}
\end{align}

where $r^i$ is a scene reference (\cref{sec:state}).
The next round starts from $t'$.

Both steps share one transformer: the ViT predictor of V-JEPA~2.1, initialized from its official weights.
The predictor processes one token sequence per view and all views use the same weights.
Every token carries a rotary position in time, row and column, as in the original predictor.
The encoder stays frozen. We train only the predictor and a few heads for action and state.

\subsection{Group Action Prediction}
\label{sec:action}

The action of one agent is also another agent's observation.
We therefore forecast it once, for the whole group. The predictor has no person slots: all tokens attend to each other, so one model serves any number and order of agents.

\vspace{3pt}\noindent\textbf{Initial Estimate.}
A siMLPe-style DCT--MLP $g$~\cite{guo2023simlpe} forecasts person $j$ from their observed joints $J^j_{\le t}$ and those of one other agent $k$, in $j$'s body frame.
We average this pairwise forecast over all other agents:
\begin{equation}
\tilde a^j=\frac{1}{N-1}\sum_{k\neq j} g\big(J^j_{\le t}, J^k_{\le t}\big).
\end{equation}
$\tilde a$ also gives every view $v$ an expected camera $\tilde C^v_{t'}$.

\vspace{3pt}\noindent\textbf{Action Tokens and Queries.}
Each joint $m$ of each agent $j$ enters the predictor as two tokens. The \emph{action token} $h_{j,m}$ embeds the history positions $J^j_{t-K+1:t,\,m}$. The \emph{action query} $q_{j,m}$ ($q_a$ in \cref{fig:framework}) is the predicted position of the joint: it starts from the initial estimate $\tilde a^j_m$, and the predictor refines it. We write $u^v$ for the action tokens and queries of all agents in view $v$, expressed in the coordinates of the expected camera $\tilde C^v_{t'}$.

\vspace{3pt}\noindent\textbf{Residual Action Head.}
The head does not forecast from scratch. It predicts a correction to the initial estimate, the residual, in the DCT domain~\cite{mao2019dct}:
\begin{equation}
\Delta^j=\mathrm{DCT}\big(a^j_{t+1:t'}-\tilde a^j\big),\qquad
\hat a^j_{t+1:t'}=\tilde a^j+\mathrm{IDCT}\big(\hat\Delta^j\big).
\end{equation}
$\hat\Delta^j$ is sampled with flow matching~\cite{lipman2023flow}.

The head is a transformer with one path per person and shared weights. A path holds the person's history, initial estimate and current noisy residual, in the person's body frame.
Person-only blocks refine each path alone, and interaction blocks between them exchange information across people, thus residuals of all people are refined together.

The head also reads the shared predictor. A visual feature $b_j$, encoded from the two latest world states of agent $j$'s own view, adds what the agent sees.

\subsection{Per-View State Readout}
\label{sec:state}

The predicted actions of all agents and the background already seen from multiple views give a strong prior for each future view. The world-state step builds on this prior. It reads every view separately from the same forecast, so it serves all agents or any subset of them. When given actions replace the predicted ones, \ours becomes an action-conditioned world model.

\vspace{3pt}\noindent\textbf{Action Conditioning.}
The predictor's input for view $v$ holds the visual tokens $x$ of its observed frames and state queries $q_s$ at time $t'$.
The actions enter in two ways.
First, we render the actions of all agents at time $\tau$ onto the $24\times24$ patch grid of view $v$.
The \emph{action patch} $m^v_{\tau,p}$ describes the joints that fall on patch $p$.
A small MLP $\phi$ embeds it and adds it to the token at the same patch:
\begin{align}
x_{\tau,p} &\leftarrow x_{\tau,p} + \phi\big(m^v_{\tau,p}\big), && \tau \le t \ \ \text{(observed actions)},\\
q_{s,p} &\leftarrow q_{s,p} + \phi\big(\hat m^v_{t',p}\big), && \text{(forecast $\hat a$)}.
\end{align}
Each person is thus marked twice: where they were, on visual tokens that show how they look, and where they will be, on the queries.
The predictor can therefore learn to retrieve the person's features from the former and place them at the latter.

Second, visual tokens read the actions $u^v$ of all agents through a cross-attention with a zero-initialized gate $\alpha$~\cite{alayrac2022flamingo,zhang2024llamaadapter}:
\begin{equation}
x \leftarrow x + \tanh(\alpha)\,\mathrm{Attn}\big(x,\, u^v\big),\qquad \alpha_0=0.
\end{equation}
The gate lets the predictor keep its pretrained prediction ability while it learns to use the actions.

\vspace{3pt}\noindent\textbf{Shared Scene Reference.}
We lift the observed frames of all agents into one point cloud $P$ with Depth Anything~3~\cite{lin2025da3}.
People are removed with SAM~3~\cite{carion2025sam3}.
$P$ is rendered into the predicted camera of each view and encoded by the frozen encoder as $r^v_p$. A binary mask $\mu^v_p$ marks the patches covered by the rendering.

\vspace{3pt}\noindent\textbf{Residual and Whole-Patch Prediction.}
A light head $H$ maps the output $o_p$ of each state query $q_s$ to an encoder feature: 
$\hat s^{\,v}_{t',p}=\mu^v_p\, r^v_p + H(o_p)$
a residual over the reference on covered patches and the whole feature on uncovered ones, where $\mu^v_p=0$ keeps the meaningless rendering out.

\begin{table*}[t]
\centering
\caption{\textbf{Multi-agent action prediction.} (1) On EgoHumans + Harmony4D, we predict action from 0.25\,s of history for every person in the native 2-, 3- and 4-person groups, and report JPE, APE and IPE (mm) averaged over 0.25, 0.5 and 0.75\,s. (2) On CMU-Mocap~\cite{cmumocap} (3 people) and the Mix1 (6 people) and Mix2 (10 people) sets of TBIFormer~\cite{peng2023tbiformer}, we predict 1\,s of action from 2\,s of history and report JPE and APE (mm, averaged over three horizons); baseline results are taken from ST-MoE~\cite{yin2026stmoe}. $\downarrow$ indicates that lower is better.}
\label{tab:action}
\label{tab:crowd}
\vspace{-0.2em}
\footnotesize\setlength{\tabcolsep}{4pt}

\begin{minipage}[t]{0.36\textwidth}\vspace{0pt}
\begin{tabular*}{\linewidth}{@{\extracolsep{\fill}}lccc@{}}
\toprule
 & \multicolumn{3}{c}{EgoHumans + Harmony4D} \\ \cmidrule(l){2-4} \addlinespace[4.82pt]
Method & JPE$\downarrow$ & APE$\downarrow$ & IPE$\downarrow$ \\ \midrule

EgoAgent~\cite{chen2025egoagent}   & -- & 119.7 & -- \\
JRFormer~\cite{xu2023jrformer}     & 157.0 & 106.0 & 181.7 \\
IAFormer~\cite{xiao2024iaformer}   & 166.1 & 105.2 & 199.1 \\

ST-MoE~\cite{yin2026stmoe}         & 156.1 & 101.1 & 185.6 \\ \midrule
\ours & \textbf{135.4} & \textbf{87.3} & \textbf{159.6} \\ \bottomrule
\end{tabular*}
\end{minipage}\hfill
\begin{minipage}[t]{0.61\textwidth}\vspace{0pt}
\begin{tabular*}{\linewidth}{@{\extracolsep{\fill}}lcccccc@{}}
\toprule
 & \multicolumn{6}{c}{CMU-Mocap / Mix1 / Mix2} \\ \cmidrule(l){2-7}
Method & \multicolumn{2}{c}{3 people} & \multicolumn{2}{c}{6 people} & \multicolumn{2}{c}{10 people} \\ \cmidrule(lr){2-3}\cmidrule(lr){4-5}\cmidrule(l){6-7}
 & JPE$\downarrow$ & APE$\downarrow$ & JPE$\downarrow$ & APE$\downarrow$ & JPE$\downarrow$ & APE$\downarrow$ \\ \midrule
JRFormer~\cite{xu2023jrformer}     & 99  & 71  & \textbf{108} & 66  & 124 & 75 \\
IAFormer~\cite{xiao2024iaformer}   & 96  & 66  & 114 & 65  & 108 & 69 \\
ST-MoE~\cite{yin2026stmoe}         & 95  & 65  & 110 & 64  & 107 & 69 \\ \midrule
\ours (action head) & \textbf{91.7} & \textbf{62.8} & 113.4 & \textbf{63.3} & \textbf{101.2} & \textbf{66.3} \\ \bottomrule
\end{tabular*}
\end{minipage}
\vspace{-1em}
\end{table*}

\subsection{Egocentric Video Readout}
\label{sec:video}

The world state $\hat s^{\,v}_{t'}$ describes the future view in feature space.
To render pixels, we condition a pretrained video diffusion model, Wan2.1-VACE~\cite{wan2025wan,jiang2025vace}. The conditions include: the predicted camera $\hat C^v$, the rendered skeletons of all agents, the world state $\hat s^{\,v}$ and the observed frames. The diffusion transformer stays frozen. We adapt it with LoRA~\cite{hu2022lora} and the condition adapters (\cref{sec:training}).
Each view is rendered separately.
Yet all views share the same group action and the same scene.

\subsection{Training \ours}
\label{sec:training}

\vspace{3pt}\noindent\textbf{Training Stages.}
The predictor starts from the official V-JEPA~2.1-L predictor with a frozen encoder. Stage~1 trains the action head and its initial estimate on actions alone; stage~2 trains the world-state step given the true future actions; stage~3 trains both steps jointly. All new branches are zero-initialized.

\vspace{3pt}\noindent\textbf{Supervision Loss.}
The predicted world state is supervised by the frozen encoder's features of the true future frame. The reconstructed scene reference is slightly misaligned with the true frame, and MSE penalizes a sharp but slightly shifted detail twice, so predictions tend to average. To avoid that, we use the spectrally adjusted MSE (AMSE)~\cite{subich2025amse}, which penalizes missing high-frequency power,
\begin{equation}
\mathcal{L}_{pred}=\mathcal{L}_\text{AMSE}\big(\hat S^{i}_{t'},\,sg[E(I^i_{t'})]\big),
\end{equation}
where $sg[\cdot]$ indicates the stop-gradient. Actions are supervised by conditional flow matching on the residual, a regression loss on the initial estimate and a physical term that penalizes ground penetration and foot sliding,
\begin{equation}
\mathcal{L}_{act}=\mathcal{L}_{fm}+\mathcal{L}_{base}+\lambda_{phys}\mathcal{L}_{phys}.
\end{equation}
The total objective is $\mathcal{L}=\mathcal{L}_{pred}+\mathcal{L}_{act}$ with $\lambda_{phys}=0.3$, averaged over agents, views and rounds.

\vspace{3pt}\noindent\textbf{Cross Teacher Forcing.}
The action and state steps learn from the \emph{other} modality's true signal while exposed to their own predictions. Neither step is thus trained on the degraded output of the other, which keeps the two objectives from pulling the shared predictor apart; inference uses predictions only.

\vspace{3pt}\noindent\textbf{Video Decoder.}
The video decoder is trained separately. Supervision includes the flow-matching objective of the video model and a feature-consistency term that compares the re-encoded output with its feature condition.
It is first trained on the true features of the future frames and then on a mix in which 70\% of the windows carry world states predicted by \ours, so that it learns to work from imperfect predictions.

\begin{table*}[t]
\centering

\caption{\textbf{World-state and video prediction} on EgoHumans + Harmony4D. Left: next-frame feature retrieval (\%) given the wearer's GT ego action. $^\dagger$With our camera input and retrieval loss. $^\ddagger$Person patches only (4,973 clips with people). Right: video under GT future poses and cameras; Cons.: cross-view consistency, normalized to 0 (last frame repeated) and 100 (real video).}
\label{tab:comparison}
\label{tab:world_state}
\label{tab:video}
\vspace{-0.2em}
\footnotesize\setlength{\tabcolsep}{4pt}

\resizebox{\textwidth}{!}{%
\begin{tabular}[t]{lcc@{}}
\toprule
 & \multicolumn{2}{c}{World-state prediction} \\ \cmidrule(l){2-3}
Method & Top-1 Acc.$\uparrow$ & mAP$\uparrow$ \\ \midrule

V-JEPA 2-AC~\cite{assran2025vjepa2} & 42.79 & 57.59 \\

EgoAgent$^\dagger$~\cite{chen2025egoagent} & 58.34 & 70.01 \\ \midrule

\ours (person patches)$^\ddagger$ & 77.84 & 84.57 \\
\ours & \textbf{89.91} & \textbf{93.48} \\ \bottomrule
\end{tabular}\hspace{2.5em}%
\begin{tabular}[t]{llccccc@{}}
\toprule
 & & \multicolumn{5}{c}{Action-controlled egocentric video generation} \\ \cmidrule(l){3-7}
Method & Backbone & PSNR$\uparrow$ & LPIPS$\downarrow$ & FVD$\downarrow$ & Pose-Follow$\uparrow$ & Cons.$\uparrow$ \\ \midrule
MultiWorld~\cite{wu2025multiworld} & Wan2.2-5B & 20.97 & 0.202 & 95.6 & 0.362 & 34.7 \\
Gamma-World~\cite{gammaworld2026} & Cosmos-2B & 20.77 & 0.195 & 70.0 & 0.430 & 33.6 \\
Solaris~\cite{savva2026solaris} & Matrix-Game-1.8B & 18.95 & 0.266 & 106.6 & 0.349 & 25.0 \\ \midrule

\ours & Wan2.1-1.3B & \textbf{21.39} & \textbf{0.175} & \textbf{51.7} & \textbf{0.740} & \textbf{50.0} \\ \bottomrule
\end{tabular}}
\vspace{-1em}
\end{table*}

\begin{figure*}[t]
    \centering
    \includegraphics[width=0.98\linewidth]{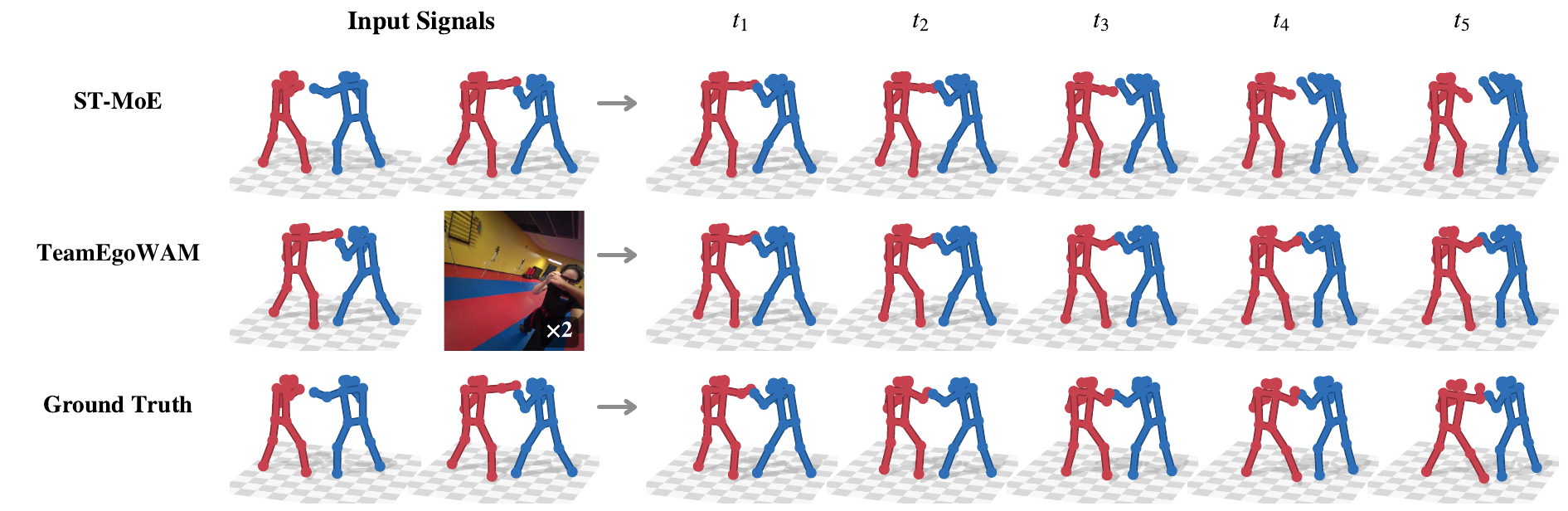}
    \vspace{-0.5em}
    \caption{\textbf{Multi-agent action prediction} of a two-person karate exchange (inputs: first and last observed frames). From the same 5-frame skeleton history, ST-MoE freezes the attacker and lets the defender drift back; \ours predicts the attacker stepping in with the punch and the defender raising the guard, close to the ground truth.}

    \label{fig:qualitative}
    \vspace{-1em}
\end{figure*}

\section{Experiments}
\label{sec:experiments}

\subsection{Experimental Setup}
\label{sec:setup}
\noindent\textbf{Datasets.}
We train \ours on all recordings of EgoHumans~\cite{khirodkar2023egohumans} and Harmony4D~\cite{khirodkar2024harmony4d} that provide synchronized egocentric videos of every participant together with 3D poses and camera calibration.
They cover 13 activities in native groups of two to four people.
The 220 recordings are split at the recording level, keeping the official test recordings, so every test recording is unseen during training.
All sequences are resampled to 20\,fps, and egocentric frames are undistorted into $384{\times}384$ pinhole images.
As in multi-person forecasting~\cite{wang2021mrt,peng2023tbiformer}, the 3D skeletons and cameras of all agents are observed over the history, and every action baseline receives the same skeletons.

\noindent\textbf{Implementation details.}
Training follows \cref{sec:training}, sampling one group size per update in proportion to its data; the checkpoint is selected by development action error, and we report the deterministic forecast.
The video backbone is Wan2.1-VACE-1.3B~\cite{wan2025wan,jiang2025vace}, fine-tuned on the same training split with a mix of predicted and true world-state features.

\subsection{3D Multi-Agent Action Prediction}
\label{sec:exp_action}
We forecast the next 15 frames of every person from 5 observed frames on all native 2-, 3- and 4-person test groups (2,394 windows).
We compare with the state-of-the-art multi-person forecasters JRFormer~\cite{xu2023jrformer}, IAFormer~\cite{xiao2024iaformer} and ST-MoE~\cite{yin2026stmoe}, all retrained from their official code on our training split.
Following~\cite{peng2023tbiformer,yin2026stmoe}, the joint position error (JPE) and the pelvis-aligned position error (APE) in mm, averaged over the 5th, 10th and 15th predicted frames, are adopted as evaluation criteria. To measure whether the agents are placed correctly relative to each other, we further report the inter-person position error (IPE), the error of the pelvis-to-pelvis vector between every pair of people, over the same horizons.

As shown in \cref{tab:action}, \ours achieves the lowest JPE, APE and IPE, reducing JPE and APE by 13.3\% and 13.6\% relative to the strongest baseline, ST-MoE, and IPE by 12.2\% relative to the strongest in IPE, JRFormer. The advantage holds for every group size (13--19\% lower JPE than ST-MoE), although one \ours model serves all group sizes while the baselines are trained separately for each. We also compare the visualizations of predicted actions with ST-MoE in Fig.~\ref{fig:qualitative}.

\subsection{World-State Prediction}
\label{sec:exp_state}
We adopt the feature-retrieval task of EgoAgent~\cite{chen2025egoagent}, adapted to the 12 interaction test recordings of our data: the predicted next world state must retrieve the true one among the states of all test frames, and we report Top-1 accuracy and mean average precision (mAP).
V-JEPA~2-AC~\cite{assran2025vjepa2} and EgoAgent are fine-tuned on our training split. All methods receive the wearer's ground-truth ego action, and \ours forecasts the actions of the other agents itself.
Besides whole-frame features, we score \ours on SAM~3 person patches, \ie, on what it must predict beyond the static background.

\begin{figure}[t]
    \centering
    \includegraphics[width=0.9\linewidth]{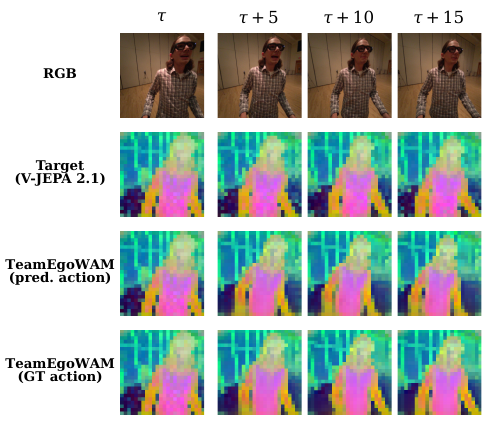}
    \vspace{-1em}
    \caption{\textbf{Predicted world states} (PCA) of one dancer's view, 5--15 frames after the last observed frame $\tau$, from predicted and from ground-truth action.}

    \label{fig:feature_compare}
    \vspace{-1em}
\end{figure}

As shown in \cref{tab:world_state} and \cref{fig:feature_compare}, \ours reaches \textbf{89.91}\% Top-1 and \textbf{93.48}\% mAP, \textbf{31.6} points above the strongest baseline, EgoAgent. On the people alone it still reaches 77.84\%, \textbf{18.3} points above EgoAgent on the same clips.
Person-patch scoring is the stricter setting for \ours: it lowers our Top-1 but raises that of copying the last observed frame (25.08$\to$37.12\%).
Beyond one step, \cref{fig:feature_compare} shows the world states of \ours up to three steps (15 frames) ahead.

\subsection{Action-Controlled Video Generation}
\label{sec:exp_video}
We decode the predicted world states into egocentric video and compare with multi-agent video world models: MultiWorld~\cite{wu2025multiworld}, built on Wan2.2-5B, Gamma-World~\cite{gammaworld2026}, built on Cosmos-Predict2.5-2B~\cite{nvidia2025cosmos25}, and Solaris~\cite{savva2026solaris}, built on the Matrix-Game-2.0~\cite{he2025matrixgame2} 1.8B DiT.
All are fine-tuned from their released checkpoints on our training windows, with their action inputs replaced by the future 3D poses and camera poses of every agent. For a controlled comparison, all video models, including ours, keep the pretrained DiT frozen and train LoRA~\cite{hu2022lora} of rank 64 with their condition encoders until the development loss plateaus, with checkpoints selected on the same development windows.

All methods observe 5 frames of every agent and generate the next 20 at 20\,fps and $256{\times}256$ resolution. We score the first 15 generated frames, the action forecasting horizon, on every agent's view of 365 non-overlapping test windows (1,047 views).
We report PSNR, LPIPS~\cite{zhang2018lpips} and FVD~\cite{unterthiner2018fvd}, Pose-Follow, the PCK@0.2 between RTMPose~\cite{jiang2023rtmpose} detections in the generated views and the conditioned skeletons, and Cons., the cross-view environment consistency of ME-World~\cite{chung2026meworld} between the views of different agents, normalized so that repeating the last observed frame scores 0 and the real videos 100.
All methods receive the same ground-truth (GT) future poses and cameras; the world-state features of \ours are \emph{predicted} by \ours from them, never taken from the future frames. Sharing the same future action isolates video generation from action-forecast errors, which \cref{tab:action} evaluates separately.

\begin{figure}[t]
    \centering
    \includegraphics[width=0.9\linewidth]{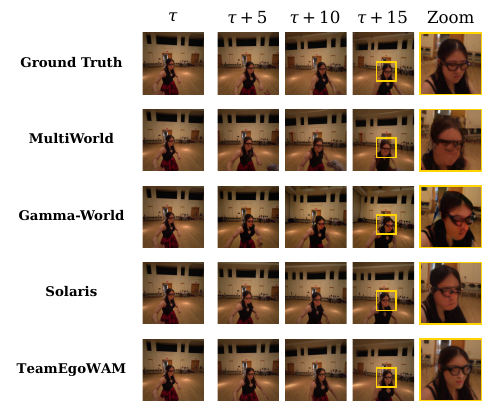}
    \vspace{-1em}
    \caption{\textbf{Action-controlled egocentric video generation} of one dancer's view under the same ground-truth future action, with the partner's face at $\tau{+}15$ enlarged (yellow box). The baselines blur or distort the face; \ours keeps it consistent with the GT.}

    \label{fig:video_compare}
    \vspace{-1em}
\end{figure}

As shown in \cref{tab:video} and \cref{fig:video_compare}, \ours achieves the best results on all five metrics with a 1.3B backbone, smaller than those of all baselines, so the gains do not come from a larger generator;
\eg, LPIPS is 0.175 vs.\ 0.195 and FVD 51.7 vs.\ 70.0 for Gamma-World, and the PSNR gain holds for every group size.
The largest gap is in Pose-Follow (\textbf{0.740} vs.\ at most 0.430): the baselines mostly lose the other agents rather than misplace their joints, as RTMPose finds 81\% of the conditioned agents in our videos and 43\% in MultiWorld's.
The views of different agents are also more consistent with each other. \ours reaches a normalized consistency of 50.0, against 34.7 for MultiWorld, without any joint denoising across views.

\begin{table}[t]
\centering
\caption{\textbf{Multi-robot manipulation on RoboFactory~\cite{qin2025robofactory}.} Video generation from one initial frame and all robot actions under the MultiWorld~\cite{wu2025multiworld} protocol, scored by FVD, LPIPS, SSIM~\cite{wang2004ssim}, PSNR and Action-Follow (robot-arm mask IoU).}
\label{tab:robofactory}
\vspace{-0.2em}
\footnotesize\setlength{\tabcolsep}{3pt}
\resizebox{\linewidth}{!}{%
\begin{tabular}{lccccc}
\toprule
Method & FVD $\downarrow$ & LPIPS $\downarrow$ & SSIM $\uparrow$ & PSNR $\uparrow$ & Action-Follow $\uparrow$ \\
\midrule
MultiWorld~\cite{wu2025multiworld} & 60.9 & 0.061 & 0.866 & 25.08 & 77.2 \\
\ours                              & \textbf{58.6} & \textbf{0.050} & \textbf{0.872} & \textbf{26.11} & \textbf{83.8} \\
\bottomrule
\end{tabular}}
\vspace{-1em}
\end{table}

\subsection{Transfer to Robot Policy Learning}
\label{sec:exp_robot}
We further test whether \ours can generalize from human groups to multi-agent robots, both in simulation and on a real humanoid.

\noindent\textbf{Simulated multi-robot manipulation.}
On the RoboFactory~\cite{qin2025robofactory} protocol of MultiWorld~\cite{wu2025multiworld}, \ours outperforms the released MultiWorld model on all metrics (\cref{tab:robofactory}), \eg, with \textbf{18\%} lower LPIPS.

\begin{figure}[t]
\centering
\includegraphics[width=\linewidth]{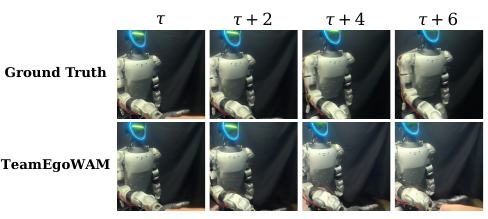}
\vspace{-1em}
\caption{\textbf{Transfer to a real humanoid.} A Unitree G1 shakes hands with a person. Shown is the person's egocentric view: ground truth and the future predicted by \ours; $\tau$ is the last observed frame.}
\label{fig:g1}
\vspace{-1em}
\end{figure}

\noindent\textbf{Real humanoid--human interaction.}
We also recorded a Unitree G1 humanoid exchanging gestures with a person, each seen from their own egocentric camera. After brief fine-tuning, \ours forecasts the action of both agents and the future of each view (\cref{fig:g1}).

\begin{table*}[t]
\centering
\caption{\textbf{Ablations.} Each row, including the full model, is fine-tuned from the final model for 2 A100-hours with one component removed or replaced, so the full row differs slightly from \cref{tab:action,tab:comparison}; w/o initial estimate replaces $\tilde a$ with the last observed pose. Metrics as in \cref{tab:action,tab:comparison}, with whole-frame retrieval (accuracy) and FD (quality, mean over the three predicted steps) on predicted world-state features; video on all 1,047 test clips, generated from the predicted skeletons, cameras and world states of each variant (of the full model for the two decoder variants), with Pose-Follow measured against the predicted skeletons and Cons. under the predicted cameras.}
\label{tab:ablation}
\vspace{-0.2em}
\footnotesize\setlength{\tabcolsep}{2pt}\noindent
\begin{tabular}[t]{@{}l@{\hspace{4pt}}ccc@{}}
\toprule
\multirow{2}{*}{Method} & \multicolumn{3}{c}{Human Action Prediction} \\
\cmidrule(l){2-4}
 & JPE $\downarrow$ & APE $\downarrow$ & IPE $\downarrow$ \\
\midrule
\ours (full)            & \textbf{135.1} & \textbf{87.2} & \textbf{159.6} \\
w/o interaction         & 142.7 & 92.7 & 169.3 \\
w/o initial estimate    & 279.6 & 126.4 & 353.1 \\
w/o vision $\to$ action & 135.3 & 87.3 & 159.9 \\
\bottomrule
\end{tabular}
\hfill
\begin{tabular}[t]{@{}l@{\hspace{4pt}}ccc@{}}
\toprule
\multirow{2}{*}{Method} & \multicolumn{3}{c}{World State Prediction} \\
\cmidrule(l){2-4}
 & Top-1 $\uparrow$ & mAP $\uparrow$ & FD $\downarrow$ \\
\midrule
\ours (full)            & \textbf{90.11} & \textbf{93.59} & \textbf{7.46} \\
w/o interaction         & 82.63 & 88.34 & 15.56 \\
w/o scene reference     & 27.91 & 41.71 & 245.4 \\
w/o action $\to$ vision & 73.75 & 81.39 & 20.33 \\
\bottomrule
\end{tabular}
\hfill
\begin{tabular}[t]{@{}l@{\hspace{4pt}}ccc@{}}
\toprule
\multirow{2}{*}{Method} & \multicolumn{3}{c}{Egocentric Video Prediction} \\
\cmidrule(l){2-4}
 & FVD $\downarrow$ & Pose-Follow $\uparrow$ & Cons. $\uparrow$ \\
\midrule
\ours (full)             & 138.5 & \textbf{0.824} & \textbf{65.4} \\
w/o interaction          & 157.2 & 0.783 & 65.2 \\
w/o action $\to$ video   & \textbf{133.2} & 0.721 & 63.2 \\
w/o feature $\to$ video  & 144.5 & 0.763 & 31.6 \\
\bottomrule
\end{tabular}
\vspace{-1em}
\end{table*}

\subsection{Scaling to Higher Team-Size Groups}
\label{sec:exp_crowd}
No public dataset provides egocentric videos of groups beyond four people, so we evaluate the action head of \ours alone on the crowd benchmark of TBIFormer~\cite{peng2023tbiformer}, following the protocol and metrics of ST-MoE~\cite{yin2026stmoe}: training on 3-person scenes and testing on 3-, 6- and 10-person scenes.
Without per-person slots, the head applies to larger groups unchanged and achieves the lowest APE on all three sets and the lowest JPE on the 3- and 10-person sets (\cref{tab:crowd}).

\subsection{World Action Model as a Policy Data Generator}
\label{sec:exp_policy}
To test \ours as a training-data generator for embodied policies, a Diffusion Policy~\cite{chi2023diffusion} drives one agent of a two-person group from 0.5\,s of both skeletons, optionally with its world-state features, and \ours generates as many windows of group action and world states as there are real ones from training-split seeds.
Adding them, followed by fine-tuning on the real data, lowers the JPE and APE of both policies at both horizons (\eg, 99.5$\to$\textbf{88.1}\,mm at 0.5\,s for skeleton only; \cref{tab:policy_data}).

\subsection{Ablation Study}
\label{sec:ablation}
We fine-tune the final model for 2 A100-hours with each component removed or replaced (\cref{tab:ablation}). For world states, Top-1 and mAP measure \emph{accuracy}, \ie, whether each prediction matches its own future frame. To also assess \emph{quality}, we report the Fr\'echet distance (FD)~\cite{heusel2017fid} between the distributions of predicted and true world-state features, which penalizes predictions that average over possible futures.

\noindent\textbf{(1) Interpersonal interaction is essential for group action.}
Forecasting every agent independently degrades every task, with \textbf{+7.6}\,mm JPE, \textbf{+5.5}\,mm APE and \textbf{+9.7}\,mm IPE, more than doubles the FD (15.56), lowers the Top-1 accuracy from 90.11 to 82.63 and degrades every video metric.

\noindent\textbf{(2) Action guides the predicted world state.}
Removing the skeleton input from the world-state step more than doubles the FD (7.46$\to$20.33) and lowers the Top-1 accuracy to 73.75, as the model can no longer place each person.

\begin{table}[t]
\centering
\caption{\textbf{\ours as a data generator for action policies.} Diffusion Policy~\cite{chi2023diffusion} is trained on real two-person recordings only, or with an equal amount of data generated by \ours and then fine-tuned on the real data. The final training stage runs until the validation error plateaus. JPE and APE (mm) of the causal rollout on the test split, averaged over the frames to 0.5\,s and 1\,s.}
\vspace{-0.2em}
\resizebox{\linewidth}{!}{
\begin{tabular}{llcccc}
\toprule
\multirow{2}{*}{Policy} & \multirow{2}{*}{Training data} & \multicolumn{2}{c}{0.5\,s} & \multicolumn{2}{c}{1\,s} \\
\cmidrule(lr){3-4}\cmidrule(lr){5-6}
 & & JPE$\downarrow$ & APE$\downarrow$ & JPE$\downarrow$ & APE$\downarrow$ \\ \midrule
\multirow{2}{*}{Skeleton only} & Real & 99.5 & 80.3 & 201.4 & 123.1 \\
 & Real + \ours & \textbf{88.1} & \textbf{74.2} & \textbf{187.7} & \textbf{117.9} \\ \midrule
\multirow{2}{*}{Skeleton + vision} & Real & 98.5 & 79.4 & 197.6 & 120.4 \\
 & Real + \ours & \textbf{89.3} & \textbf{73.6} & \textbf{191.6} & \textbf{114.6} \\ \bottomrule
\end{tabular}
}
\label{tab:policy_data}
\vspace{-1em}
\end{table}

\noindent\textbf{(3) Both steps refine a prior.}
Action is predicted as a residual over the initial estimate, and the world state as a residual over the scene reference wherever it covers a patch.
Replacing the initial estimate with the last observed pose more than doubles the JPE (135.1$\to$279.6) and the IPE (159.6$\to$353.1); removing the scene reference, which supplies content that is not yet visible, raises the FD more than thirtyfold (7.46$\to$245.4) and lowers the Top-1 accuracy to below a third (90.11$\to$27.91).

\noindent\textbf{(4) Action and world state make the video follow the forecast.}
Without the rendered skeletons, the decoder is no longer bound to the predicted action: it attains a slightly lower FVD (138.5$\to$133.2), but its videos follow the forecast far less (Pose-Follow 0.824$\to$0.721) and agree less across views (Cons.\ 65.4$\to$63.2).
FVD compares only the distribution of generated and real videos, so it rewards any plausible motion; the action condition trades this small margin for videos that show the predicted future.
Without the world-state features, Pose-Follow drops to 0.763 and the consistency halves (65.4$\to$31.6).
\section{Conclusion and Future Work}
\label{sec:conclusion}
We presented \ours, a multi-agent egocentric world action model in which one predictor, shared by all views, forecasts the 3D action of the whole group and the future world state seen by every agent.
Its fused group action and shared scene reference let one model serve action forecasting, world-state prediction and consistent multi-view video for any group size. 

Future work will explore longer horizons and joint training on single- and multi-agent data at larger scale.
Beyond serving as a data generator, we will integrate \ours into embodied agents toward closed-loop human--robot and multi-robot collaboration.

{
    \small
    \bibliographystyle{ieeenat_fullname}
    \bibliography{main}
}

\end{document}